\documentclass[runningheads]{llncs}
\usepackage[T1]{fontenc}
\usepackage{lmodern}
\usepackage{graphicx}
\usepackage[section]{placeins}
\usepackage{amsmath,amssymb,booktabs,multirow,microtype,xcolor}
\usepackage[hidelinks]{hyperref}
\usepackage{orcidlink}
\renewcommand{\orcidID}[1]{\unskip\,\orcidlink{#1}}
\newcommand{\ind}[1]{\mathbf{1}\!\left[#1\right]}
\newcommand{\Ncl}{\mathcal N[v]}
\newcommand{\bits}{\{0,1\}}
\newcommand{\argmax}{\operatorname*{arg\,max}}
\newcommand{\mean}{\operatorname{mean}}
\newcommand{\sg}{\operatorname{sg}}

\spnewtheorem*{proofsketch}{Proof sketch}{\itshape}{\rmfamily}
\begin{document}
\title{Logic Gate Graph Neural Networks with Exact Count-Preserving Rules}
\titlerunning{Logic Gate Graph Neural Networks}
\author{Dehn Xu\inst{1,2}\orcidID{0009-0005-8457-8153} \and
Tim Katzke\inst{1,2}\orcidID{0009-0000-0154-7735} \and
Emmanuel Müller\inst{1,2}\orcidID{0000-0002-5409-6875}}

\authorrunning{D. Xu et al.}

\institute{Department of Computer Science, TU Dortmund University, Germany \and
Research Center Trustworthy Data Science and Security, UA Ruhr, Germany \\
\email{\{dehn.xu,tim.katzke\}@tu-dortmund.de}}
\maketitle

\begin{abstract}
Many Graph Neural Network (GNN) explainers select influential subgraphs for local predictions, but do not show which patterns the GNN uses across a class. Logic-based explanations address this with logical rules over combinations of subgraph patterns (motifs).
However, these rules act as surrogates to the trained GNN and can disagree with the model.
Self-explainable logic GNNs, such as LogiX-GIN, train continuous units and binarize them afterward, so their rules likewise describe a network that can predict differently from the trained continuous network.
We propose a Logic Gate Graph Neural Network (LGGNN) that uses discrete logic gates during training and inference.
The trained network can be translated into exact circuit rules, with node-threshold bits expressible in graded modal logic for binary node features.
Across seven graph classification datasets, LGGNN beats the compared self-explainable GNNs on average, achieving a mean test accuracy of 87.16\%, above GIN's 86.74\%.
To summarize the circuit rules, we also fit shorter motif rules by tracing class votes to subgraphs.
These motif rules agree with the model's predictions on 71.24\%--100.00\% of test graphs and achieve higher overall mean fidelity than the baselines.

\end{abstract}

\section{Introduction}
\label{sec:introduction}
Graph neural networks (GNNs), including GIN~\cite{gin}, classify graphs by aggregating messages from neighboring nodes.
Combinations of node and neighborhood features, mixed over several layers, determine the resulting predictions, making them hard to explain.
The need for explainable predictions is particularly relevant in high-stakes domains such as medical imaging, where graph representations can encode semantically meaningful visual features~\cite{Xu_2026}.

Post hoc explainers~\cite{gnnexplainer,pgexplainer} select subgraphs to explain a GNN's predictions.
For a molecule classified as mutagenic, such an explainer might identify a ring-shaped motif pattern.
However, such local explanations do not show which patterns the GNN uses across the class.
Global logic-based explainers, such as GLGExplainer, GraphTrail, and LogicXGNN~\cite{glg,graphtrail,logicxgnn}, fit rules to subgraph patterns but may contradict the behavior of the trained GNN.

\begin{figure}[!tbp]
\centering
\includegraphics[width=\textwidth]{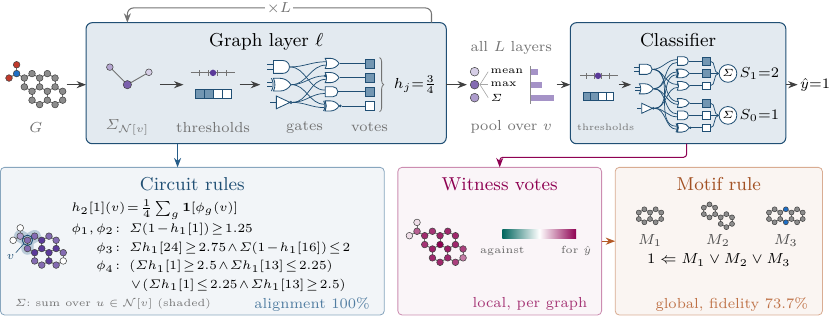}
\caption{LGGNN (seed 0) classifies a MUTAG test molecule (top) and provides circuit rules, local witness votes, and a motif rule (bottom). Here, $h_\ell[j]$ is unit $j$ of layer $\ell$, and $S_c$ is the class vote count.}
\label{fig:pipeline}
\end{figure}

We propose Logic Gate Graph Neural Networks (LGGNNs), which use logic gate blocks in every message-passing (graph) layer and in the classifier (Figure~\ref{fig:pipeline}).
Differentiable logic gate networks (DLGNs)~\cite{petersen} learn two-input Boolean circuits by gradient descent, usually with continuous relaxation during training.
To close the discretization gap~\cite{align}, LGGNN uses straight-through estimation.
Each graph layer sums the node's value and its neighbors' values, compares the sum against thresholds, and passes the bits to a gate block.

Our main contributions are as follows.
First, we introduce LGGNN, a model that trains discrete logic gate circuits directly from labels without relying on a teacher GNN (Section~\ref{sec:model}).
Second, we derive exact circuit rules and shorter motif rules from the trained network (Section~\ref{sec:rules}).
Finally, we evaluate our approach against GIN with GraphTrail as a post hoc explainer and against LogiX-GIN on seven graph and three node datasets over 10 seeds (Section~\ref{sec:experiments}).

\section{Related Work}
\label{sec:related}

Pluska et al.~\cite{pluska} distill a trained GNN into a decision tree over counting formulas.
In LGGNN, counting conditions are obtained by summing Boolean predicates over the neighbors, then applying a threshold to the resulting sums. These conditions can be expressed in graded modal logic~\cite{barcelo} for binary node features (Section~\ref{sec:rules}).
GLGExplainer~\cite{glg} aggregates subgraphs generated by a local explainer and subsequently fits Boolean formulas to these aggregated groups.
GraphTrail~\cite{graphtrail}, employed as the post hoc baseline in this study, ranks computation trees by their Shapley values and then fits rules via symbolic regression.
A more recent study proposes LogicXGNN~\cite{logicxgnn}, a post hoc framework that grounds its explanations by capturing the GNN's message-passing structure and evaluates its rules on input graphs rather than in a concept space.

GraphChef~\cite{graphchef} trains neural layers and then extracts decision trees over their discrete hidden states.
Other self-explainable GNNs use different forms of explanation: PiGNN~\cite{pignn} uses prototypes, GIB~\cite{gib} selects subgraphs, and KerGNN~\cite{kergnn} uses graph filters.
LogiX-GIN~\cite{logix} employs GIN-style aggregation and readout in conjunction with weighted-sum threshold units derived from TELL~\cite{tell}.
Their model first trains its layers to match the hidden states of a GIN teacher with Gumbel-sigmoid activations, then trains the whole model end-to-end, and finally applies sparsity-regularized Hoyer fine-tuning.
In their released implementation, the reported accuracy comes from the soft network, while the rules obtained via thresholding predict differently, as shown in Section~\ref{sec:experiments}.
LGGNN reports the accuracy of the discrete circuit described by its rules and trains without a teacher GNN.

Convolutional DLGNs~\cite{convdlgn} apply gate trees to image patches, and differentiable weightless networks~\cite{dwn} feed thermometer-encoded inputs to learned lookup tables.
LGGNN likewise splits each input into threshold bits, but applies the gates to sums over neighborhoods.
Closest to LGGNN, GLANCE~\cite{glance} applies one logic layer to node representations for heterophilous node classification, whereas LGGNN uses gates in every graph layer and in the classifier, for both node and graph classification.
Binary GNNs~\cite{bahri,bigcn} binarize weights and activations but keep weighted aggregation, which does not reduce to gate-level rules.
\section{Logic Gate Graph Neural Networks}
\label{sec:model}

LGGNN utilizes threshold comparisons, Boolean gates, and vote counts in the forward pass shown in Figure~\ref{fig:pipeline}.
Section~\ref{sec:rules} translates these operations into rules.
Let $G=(V, E, X)$ be an undirected graph with node features $x_v\in\mathbb R^{d_0}$ and no edge features.
The closed neighborhood $\Ncl$ is a multiset containing $v$ and one entry per incident edge, so an explicit self-loop adds a second copy of $v$.

\paragraph{Aggregation and Thresholding.}
We begin with $h_v^{(0)} = x_v$. At each layer, we sum the values from the previous layer and their complements over $\Ncl$. For each scalar $a_i$ in the resulting vector, we calculate $B$ threshold bits as follows:
\begin{equation}
\begin{aligned}
a_v^{(\ell)}&=\sum_{u\in\Ncl}\left[h_u^{(\ell-1)},\,1-h_u^{(\ell-1)}\right],\\
b_{i,\rho}(a)&=\ind{(a_i-\mu_i)/s_i>\theta_{i,\rho}},\qquad \rho=1,\ldots,B.
\end{aligned}
\label{eq:aggregate}
\end{equation}
$\mu_i$ and $\sigma_i$ are the mean and standard deviation, calculated from the initial training batch.
The scaling factor is set as $s_i=\max(\sigma_i,1)$ to prevent division by zero.
For each threshold $\theta_{i,\rho}$, we take two neighboring values from the first training batch and place the threshold between them, choosing it to approximate the $\rho/(B+1)$ quantile.
If the values are repeated or constant, we use evenly spaced thresholds instead.
The thresholds are set once and then stay fixed.

\paragraph{Gate Blocks and Voting.}
A gate block processes the threshold bits through $D$ stages of two-input gates.
Each gate learns 1 of the 16 possible Boolean functions $f:\bits^2\to\bits$ and selects each input from at most 16 fixed candidate connections.
A final gate depends on at most $2^D$ threshold bits, thus its truth table has at most $2^{2^D}$ rows.
In contrast, the TELL threshold units can take all $m$ input bits, and a strict majority over those bits requires $\binom{m}{\lceil(m+1)/2\rceil}$ conjunctions in disjunctive normal form. 

Each hidden unit $j$ has a group $\mathcal{G}_{\ell,j}$ of $k_\ell=4$ final gates.
Let $z_g (v)$ be the Boolean output of gate $g$ at node $v$. Unit $j$ corresponds to taking the fraction of firing gates:
\begin{equation}
h_{v,j}^{(\ell)}=\frac{1}{k_\ell}\sum_{g\in\mathcal G_{\ell,j}}z_g(v)
\in\{0,1/k_\ell,\ldots,1\}.
\label{eq:votes}
\end{equation}

\paragraph{Readout and Classifier.} 
For graph classification, we use the readout from LogiX-GIN~\cite{logix}: the hidden values from all $L$ layers are concatenated for each node, then pooled over all nodes using mean, max, and sum.
\begin{equation}
H_v = [h_v^{(1)}, \ldots, h_v^{(L)}], \qquad
r_G = \left[ \mean_{v\in V} H_v, \, \max_{v\in V}H_v, \, \sum_{v\in V}H_v \right].
\label{eq:readout}
\end{equation}
The classifier applies thresholds to $[r_G, 1-r_G]$ and passes the bits on to a gate block.
Each class $c$ is associated with a group of $k_{\mathrm{out}}$ final gates, of which $S_c$ are activated.
Before applying the softmax function, the classifier scales the vote totals according to the rule of thumb in~\cite[Appendix A.2]{convdlgn}.
The classifier then predicts the class with the highest vote count.
In the event of a tie, it selects the class with the smallest index:
\begin{equation}
p_c(G) = \frac{\exp(S_c/\sqrt{k_{\mathrm{out}}})}{\sum_{d} \exp(S_d/\sqrt{k_{\mathrm{out}}})},
\qquad \widehat y(G) = \argmax_c S_c.
\label{eq:classifier}
\end{equation}
For node classification, the classifier reads $[H_v, 1-H_v]$ directly, without pooling.

\paragraph{Training.}

From the first optimization step, the forward pass applies discrete threshold bits, gates, and connections.
Consider a discrete value $d$ and a relaxed surrogate $s$.
The straight-through approximation $\sg(d-s)+s$ evaluates to $d$ during the forward pass while permitting gradients to propagate through $s$. Here, $\sg$ blocks gradients~\cite{bengio}.
We use a logistic sigmoid as the threshold surrogate and a softmax-weighted mixture of the multilinear extensions of all 16 Boolean functions as the gate surrogate.
For each gate input, training learns weights over a fixed pool of candidates, initialized at random~\cite{mommen}, and selects the highest-weight candidate.
For each candidate's weight, \texttt{torchlogix}~\cite{torchlogix} sums the incoming gradient multiplied by the signed candidate input $2x-1$ over the batch.
The training objective is cross-entropy on the labels with no teacher and no gate entropy penalty.

\section{From Circuits to Rules}
\label{sec:rules}

\paragraph{Circuit Rules.}
Composing the trained stages gives a truth table for each final gate.
Assume each input takes values from a set called its input domain.
The truth table is reduced to disjunctive normal form (DNF), and threshold bit combinations that are unattainable by any input in these domains are designated as don't-cares~\cite{mccluskey,sympy}.
Each clause is a conjunction of interval conditions, each of which imposes a lower bound, an upper bound, or both on a single input.
$\phi_{\ell,j,g}$ represents the formula associated with gate $g$ in hidden unit $j$ at layer $\ell$.
Replacing each gate output in Eq.~\eqref{eq:votes} with $\ind{\phi_{\ell,j,g}(v)}$ maintains the hidden value, even in cases with repeated gates or overlapping formulas.

Starting from layer 2, every summed value is a multiple of $1/k_{\ell-1}$.
Under exact arithmetic, setting the threshold on the uncomplemented sum to $\tau = \mu_i + s_i \theta_{i,\rho}$ is equivalent to counting how often the gate formulas from the preceding layer are satisfied.
\begin{equation}
\sum_{u\in\Ncl}h_{u,j}^{(\ell-1)}>\tau
\quad\Longleftrightarrow\quad
\sum_{u\in\Ncl}\sum_{g\in\mathcal G_{\ell-1,j}}
\ind{\phi_{\ell-1,j,g}(u)}>k_{\ell-1}\tau.
\label{eq:count}
\end{equation}
The complement sum is the same count test on the negated formulas $\lnot\phi_{\ell-1,j,g}$, since $\sum_{u\in\Ncl}(1-h_{u,j}^{(\ell-1)})$ is the count (in units of $1/k_{\ell-1}$) of the gate evaluations on which the negated formulas hold.
For example, the condition $\sum_{u\in\Ncl}(1-h_1[1](u))\geq1.25$ in Figure~\ref{fig:pipeline} is a count on the quarter-valued grid of $k_1=4$ gates.
Let $N_g(v)$ count the entries of $\Ncl$ satisfying $\phi_g=\phi_{\ell-1,j,g}$, and set $\kappa=k_{\ell-1}\tau$.
When $\kappa \geq 0$, the count test is satisfied if and only if at least one way to distribute $\lfloor \kappa \rfloor+1$ required votes among the gates is met.
An allocation is met when $N_g(v) \geq n_g$ holds for every gate $g$.
Here, $n_g$ is the number of votes required from gate $g$.
For $\kappa<0$, the test always holds.
When each gate is counted individually, overlapping formulas can lead to multiple counts of the same node, one for each gate.
The condition $N_g(v)\geq n_g$ is true if and only if $\left(\phi_g \land \Diamond_{\geq n_g-1}\phi_g\right) \lor \Diamond_{\geq n_g}\phi_g$ holds at $v$.
By induction over the layers, when node features are binary and the graph has no multi-edges, every node-threshold bit can be expressed as a graded modal logic formula~\cite{barcelo}.

Let $\psi_\nu$ denote distinct non-constant classifier formulas, $w_{c,\nu}$ denote the number of class-$c$ gates computing formula $\psi_\nu$, and $\beta_c$ denote the number of constant-one gates for that class.
The rules compute the class vote total as $S_c(G)=\beta_c+\sum_\nu w_{c,\nu}\ind{\psi_\nu(r_G)}$.

Predicates in the trained circuit are determined by evaluating threshold comparisons in float32 and observing when the result changes.
Neighborhood sums are calculated with the model's arithmetic.
As mean-pooled values are rounded to float32 before comparison, the rules compare the unrounded mean with a threshold halfway between the two adjacent float32 values at which the comparison changes. In the case of a tie, the value is rounded to the float32 value with an even last bit.

If every formula $\phi_{\ell,j,g}$ and every $\psi_\nu$ in the rules agree with the truth table of their respective gates, and every threshold agrees with the bit $b_{i,\rho}$ of the model on its domain, then every gate is reproduced on its domain.
If the values $a_v^{(\ell)}$ and $r_G$ lie within their respective domains, this property holds layer by layer. Therefore, the rules reproduce the vote totals $S_c$ and the prediction $\widehat y(G)$.
We verified separately that using exact comparisons of all possible mean-pooled values with these thresholds recreates all classifier bits used by the rules, for graphs of up to 4,194,304 nodes ($k_\ell \cdot n \leq 2^{24}$). This is the maximum number of nodes in a graph for which sums of hidden values in the model remain exact when calculated using float32.

\paragraph{Motif Rules.}
The classifiers average 372.8--921.6 different non-constant formulas per model across datasets.
Hence, we fit shorter rules over recurring subgraphs, which we find by tracing lower bound conditions such as $r_{G,i}>\tau$ in satisfied classifier clauses back to nodes.
For max pooling, the starting nodes attain the maximum. For mean and sum pooling, their hidden values are positive.
From the starting nodes, the trace follows satisfied gate clauses backward through the graph layers, skipping units that activate on most nodes.
For predicted class $c$, each satisfied clause of formula $\psi_\nu$ adds the vote margin $w_{c,\nu}-\max_{d\neq c}w_{d,\nu}$ to its traced nodes.
A node's \emph{witness vote} sums these margins, with positive totals favoring $c$ and showing which nodes support the prediction (Figure~\ref{fig:pipeline}, bottom).

We take induced subgraphs of regions traced from clauses with positive margins.
Cyclic regions retain their 2-core, while acyclic regions stay whole.
Candidates with more than 15 nodes are discarded, and isomorphic candidates sharing the same categorical labels are merged.
Let $m_j(G)$ indicate whether $G$ contains motif $M_j$ as an induced subgraph with matching labels.
All seven graph datasets are binary classification tasks; therefore, we fit a rule $R_c$ that predicts $c$ when it holds and the other class otherwise.
We use beam search to find $R_c$ in DNF with at most four clauses of at most three literals $m_j$ or $\neg m_j$ each.
The search scores a rule by the fraction of training graphs on which it matches the model's prediction, minus $0.01$ per literal.

\section{Experiments}
\label{sec:experiments}

\paragraph{Datasets and Protocol.}
The evaluation uses LogiX-GIN's seven graph and three node classification datasets~\cite{logix}.
The molecular and protein datasets are the TU versions~\cite{tu} of MUTAG~\cite{mutag}, Mutagenicity~\cite{mutagenicity}, NCI1~\cite{nci1}, and PROTEINS~\cite{proteingraphs}, and the MoleculeNet version~\cite{moleculenet} of BBBP~\cite{bbbp}.
The synthetic graph datasets are BA2Motifs~\cite{pgexplainer} and BAMultiShapes~\cite{glg}.
The node datasets are BAShapes, BACommunity, and TreeGrid~\cite{gnnexplainer}.
\emph{Alignment} and \emph{fidelity} are the fractions of graphs on which the circuit rules and a motif rule, respectively, predict the model's class, and \emph{rule accuracy} is the fraction on which a motif rule predicts the true label.

We run GIN, LogiX-GIN, and LGGNN with seeds 0--9 on identical, approximately 80/10/10 splits for graph datasets and fixed masks for node datasets.
LGGNN uses $B=4$ and $D=2$, with five graph layers for graph datasets and TreeGrid and three for BAShapes and BACommunity.
The LGGNN architecture is fixed without a hyperparameter search, while both GIN and LogiX-GIN adopt the hyperparameters provided in~\cite[Appendix I]{logix}.
LGGNN hidden dimensions are matched to those of LogiX-GIN: 16 for BA2Motifs, BBBP, and BACommunity, and 32 elsewhere, which gives the graph classifiers $k_{\mathrm{out}}=240$ and $480$ final gates per class, respectively.
We train LGGNN with \texttt{torchlogix}~\cite{torchlogix} for 3000 epochs using AdamW~\cite{adamw}, an initial learning rate of 0.01, and weight decay $10^{-4}$.
The batch size is set to 32 graphs, or 32 seed nodes with up to 25 sampled neighbors per layer, and node datasets are evaluated on the full graph.
We select checkpoints by highest validation accuracy, breaking ties by lowest validation loss, then earliest epoch.
Motif discovery and rule fitting use only the training split.

\begin{table}[!tbp]
\caption{Test accuracy (\%). GIN, LogiX-GIN, and LGGNN use seeds 0--9 on identical splits (mean $\pm$ sample standard deviation). GIN applies ReLU to each layer's output, whereas LogiX-GIN's teacher pushes it toward binary values with Gumbel-sigmoid. $\dagger$: published means from \cite{logix}. Highest means are \textbf{bold} and second-highest \underline{underlined}. Soft and Binarized evaluate the same LogiX-GIN checkpoints before and after binarization.}
\label{tab:accuracy}
\centering
\setlength{\tabcolsep}{2.2pt}
\providecommand{\best}[1]{\text{\fontseries{b}\selectfont#1}}
\resizebox{\textwidth}{!}{%
\begin{tabular}{lccccccccc}
\toprule
& \multicolumn{2}{c}{GIN} & & & & \multicolumn{3}{c}{LogiX-GIN} &\\
\cmidrule(lr){2-3}\cmidrule(lr){7-9}
Dataset & Ours & Published$^\dagger$ & PiGNN$^\dagger$ & GIB$^\dagger$ & KerGNN$^\dagger$ & Published$^\dagger$ & Soft & Binarized & LGGNN\\
\midrule
BA2Motifs & $\best{100.00}$\,{\tiny${\pm}0.00$} & $\best{100.00}$ & $\phantom{0}\underline{99.89}$ & $\best{100.00}$ & $\phantom{0}98.80$ & $\best{100.00}$ & $\best{100.00}$\,{\tiny$\phantom{0}{\pm}0.00$} & $\phantom{0}63.60$ & $\best{100.00}$\,{\tiny${\pm}0.00$}\\
BAMultiShapes & $\best{100.00}$\,{\tiny${\pm}0.00$} & $\best{100.00}$ & $\phantom{0}85.40$ & $\phantom{0}\underline{97.60}$ & $\phantom{0}83.20$ & $\best{100.00}$ & $\best{100.00}$\,{\tiny$\phantom{0}{\pm}0.00$} & $\phantom{0}92.40$ & $\best{100.00}$\,{\tiny${\pm}0.00$}\\
BBBP & $\phantom{0}\underline{87.50}$\,{\tiny${\pm}1.01$} & $\phantom{0}\best{87.95}$ & $\phantom{0}83.54$ & $\phantom{0}84.78$ & $\phantom{0}84.12$ & $\phantom{0}85.90$ & $\phantom{0}86.32$\,{\tiny$\phantom{0}{\pm}1.98$} & $\phantom{0}73.24$ & $\phantom{0}\underline{87.50}$\,{\tiny${\pm}2.11$}\\
MUTAG & $\phantom{0}84.21$\,{\tiny${\pm}9.61$} & $\phantom{0}84.74$ & $\phantom{0}82.51$ & $\phantom{0}\best{90.53}$ & $\phantom{0}82.11$ & $\phantom{0}82.63$ & $\phantom{0}77.89$\,{\tiny${\pm}13.77$} & $\phantom{0}71.05$ & $\phantom{0}\underline{89.47}$\,{\tiny${\pm}6.08$}\\
Mutagenicity & $\phantom{0}\best{82.47}$\,{\tiny${\pm}1.80$} & $\phantom{0}82.21$ & $\phantom{0}\underline{82.39}$ & $\phantom{0}80.14$ & $\phantom{0}73.32$ & $\phantom{0}79.31$ & $\phantom{0}76.87$\,{\tiny$\phantom{0}{\pm}4.44$} & $\phantom{0}64.61$ & $\phantom{0}80.67$\,{\tiny${\pm}2.17$}\\
NCI1 & $\phantom{0}\underline{81.68}$\,{\tiny${\pm}1.28$} & $\phantom{0}\best{81.87}$ & $\phantom{0}78.54$ & $\phantom{0}78.15$ & $\phantom{0}69.00$ & $\phantom{0}78.93$ & $\phantom{0}79.61$\,{\tiny$\phantom{0}{\pm}1.23$} & $\phantom{0}57.69$ & $\phantom{0}78.44$\,{\tiny${\pm}1.69$}\\
PROTEINS & $\phantom{0}71.34$\,{\tiny${\pm}4.09$} & $\phantom{0}72.59$ & $\phantom{0}70.00$ & $\phantom{0}68.47$ & $\phantom{0}72.97$ & $\phantom{0}72.05$ & $\phantom{0}\underline{73.12}$\,{\tiny$\phantom{0}{\pm}3.13$} & $\phantom{0}60.09$ & $\phantom{0}\best{74.02}$\,{\tiny${\pm}2.32$}\\
\midrule
BAShapes & $\phantom{0}\best{97.14}$\,{\tiny${\pm}0.00$} & $\phantom{0}\best{97.14}$ & -- & -- & -- & $\phantom{0}94.29$ & $\phantom{0}95.14$\,{\tiny$\phantom{0}{\pm}1.38$} & $\phantom{0}77.86$ & $\phantom{0}\underline{96.14}$\,{\tiny${\pm}3.16$}\\
BACommunity & $\phantom{0}79.29$\,{\tiny${\pm}2.84$} & $\phantom{0}81.00$ & -- & -- & -- & $\phantom{0}\underline{84.14}$ & $\phantom{0}73.64$\,{\tiny$\phantom{0}{\pm}5.44$} & $\phantom{0}54.64$ & $\phantom{0}\best{86.64}$\,{\tiny${\pm}2.28$}\\
TreeGrid & $\phantom{0}\underline{99.84}$\,{\tiny${\pm}0.34$} & $\best{100.00}$ & -- & -- & -- & $\phantom{0}98.71$ & $\phantom{0}98.63$\,{\tiny$\phantom{0}{\pm}0.85$} & $\phantom{0}76.45$ & $\best{100.00}$\,{\tiny${\pm}0.00$}\\
\midrule
Mean, graph tasks & $\phantom{0}86.74$ & $\phantom{0}\underline{87.05}$ & $\phantom{0}83.18$ & $\phantom{0}85.67$ & $\phantom{0}80.50$ & $\phantom{0}85.55$ & $\phantom{0}84.83$ & $\phantom{0}68.95$ & $\phantom{0}\best{87.16}$\\
Mean, all datasets & $\phantom{0}88.35$ & $\phantom{0}\underline{88.75}$ & -- & -- & -- & $\phantom{0}87.60$ & $\phantom{0}86.12$ & $\phantom{0}69.16$ & $\phantom{0}\best{89.29}$\\
\bottomrule
\end{tabular}}
\end{table}

\paragraph{Accuracy.}
Table~\ref{tab:accuracy} shows LGGNN reaching 87.16\% mean test accuracy across seven graph datasets, compared to 86.74\% for our GIN run and 85.67\% for GIB, the highest published mean among the listed self-explainable GNNs.
Across the 10 datasets, the means are 89.29\% for LGGNN and 88.35\% for GIN.
LGGNN either matches or exceeds both our LogiX-GIN runs and the published LogiX-GIN results on 9 of the 10 datasets.
On NCI1, the accuracy of LGGNN is lower than that of our LogiX-GIN and GIN runs by 1.17 and 3.24 percentage points (pp), respectively.
The LogiX-GIN runs fall noticeably below published means on MUTAG, Mutagenicity, and BACommunity.

\paragraph{Sensitivity.}
For seeds 0--2, we compared $B \in \{2,8\}$, $D \in \{1,3\}$, and mean, max, and sum pooling alone and in pairs against our default settings using Holm-corrected paired Wilcoxon tests.
Across the 10 datasets, changing $B$ or $D$ reduced the mean test accuracy.
However, after applying Holm correction, none of these changes were statistically significant.
With $D=3$, training and circuit rule computation took about 1.4 times and 13 times as long, respectively.
On the seven graph datasets, only mean and max pooling on their own significantly reduced accuracy by $2.4$ and $1.8$ pp, respectively ($p=0.007$ and $p=0.04$ after Holm). In comparison, all other pooling variants lost between $0.5$ and $1.7$ pp.

\paragraph{Circuit Rules.}
The circuit rules reproduce every hidden value and prediction on all splits of the 70 graph models and thus reach the LGGNN accuracies in Table~\ref{tab:accuracy}, with 100.00\% alignment on test graphs.
For LogiX-GIN, binarization thresholds soft predicates and unit outputs at 0.5, as in Proposition~1 of~\cite{logix}.
We evaluate the soft and binarized LogiX-GIN networks using the same checkpoints before Hoyer fine-tuning.
As indicated in Table~\ref{tab:accuracy}, binarization reduces mean accuracy across all datasets, from a 6.84-pp drop on MUTAG to a 36.40-pp drop on BA2Motifs, and changes the graph-dataset mean from 84.83\% to 68.95\%.

\begin{table}[!tbp]
\caption{Motif rule performance on 7 datasets over 10 seeds. Motif rule means $\pm$ SD include constant predictions for runs without motifs.
Constant is the model's most frequent training prediction. Motifs averages distinct motifs over seeds with motif rules.
Bold marks highest motif-rule means.}
\label{tab:explanations}
\centering
\begin{minipage}{\linewidth}
\setlength{\tabcolsep}{1.5pt}
\noindent\resizebox{\linewidth}{!}{\begin{tabular}{@{}l@{\hspace{6pt}}l c r@{.}l@{\kern.9pt}l r@{.}l@{\kern.9pt}l c@{\hspace{6pt}}c@{}}
\toprule
\multirow{2}{*}[-2.5pt]{Dataset} & \multirow{2}{*}[-2.5pt]{Method} & \multicolumn{4}{c}{Fidelity (\%)} & \multicolumn{3}{c}{Accuracy (\%)} & \multirow{2}{*}[-2.5pt]{Motifs} & \multirow{2}{*}[-2.5pt]{\shortstack{Motif\\rules found}} \\
\cmidrule(lr){3-6}\cmidrule(lr){7-9}
 & & \textcolor{black!65}{Constant} & \multicolumn{3}{c}{Motif rule} & \multicolumn{3}{c}{Motif rule} & & \\
\midrule
\multirow{3}{*}{BA2Motifs} & GraphTrail & \textcolor{black!65}{49.70} & $99$ & $00$ & {\fontsize{6}{7}\selectfont${\pm}1.41$} & $99$ & $00$ & {\fontsize{6}{7}\selectfont${\pm}1.41$} & 1.9 & 10/10\\
 & LogiX-GIN & \textcolor{black!65}{52.50} & $89$ & $20$ & {\fontsize{6}{7}\selectfont${\pm}20.12$} & $89$ & $60$ & {\fontsize{6}{7}\selectfont${\pm}22.25$} & 1.0 & 9/10\\
 & LGGNN & \textcolor{black!65}{49.70} & {\fontseries{b}\selectfont 100} & {\fontseries{b}\selectfont 00} & {\fontsize{6}{7}\selectfont${\pm}0.00$} & {\fontseries{b}\selectfont 100} & {\fontseries{b}\selectfont 00} & {\fontsize{6}{7}\selectfont${\pm}0.00$} & 1.0 & 10/10\\
\addlinespace[2pt]
\multirow{3}{*}{BAMultiShapes} & GraphTrail & \textcolor{black!65}{49.70} & $80$ & $90$ & {\fontsize{6}{7}\selectfont${\pm}6.26$} & $80$ & $90$ & {\fontsize{6}{7}\selectfont${\pm}6.26$} & 4.6 & 10/10\\
 & LogiX-GIN & \textcolor{black!65}{51.20} & $96$ & $50$ & {\fontsize{6}{7}\selectfont${\pm}3.98$} & $97$ & $40$ & {\fontsize{6}{7}\selectfont${\pm}4.06$} & 3.3 & 10/10\\
 & LGGNN & \textcolor{black!65}{49.70} & {\fontseries{b}\selectfont 100} & {\fontseries{b}\selectfont 00} & {\fontsize{6}{7}\selectfont${\pm}0.00$} & {\fontseries{b}\selectfont 100} & {\fontseries{b}\selectfont 00} & {\fontsize{6}{7}\selectfont${\pm}0.00$} & 3.6 & 10/10\\
\addlinespace[2pt]
\multirow{3}{*}{BBBP} & GraphTrail & \textcolor{black!65}{79.31} & $84$ & $75$ & {\fontsize{6}{7}\selectfont${\pm}2.61$} & $81$ & $27$ & {\fontsize{6}{7}\selectfont${\pm}3.04$} & 5.1 & 10/10\\
 & LogiX-GIN & \textcolor{black!65}{85.78} & {\fontseries{b}\selectfont 90} & {\fontseries{b}\selectfont 78} & {\fontsize{6}{7}\selectfont${\pm}4.91$} & $81$ & $27$ & {\fontsize{6}{7}\selectfont${\pm}4.30$} & 2.7 & 6/10\\
 & LGGNN & \textcolor{black!65}{81.08} & $89$ & $17$ & {\fontsize{6}{7}\selectfont${\pm}1.88$} & {\fontseries{b}\selectfont 83} & {\fontseries{b}\selectfont 73} & {\fontsize{6}{7}\selectfont${\pm}1.80$} & 2.1 & 10/10\\
\addlinespace[2pt]
\multirow{3}{*}{MUTAG} & GraphTrail & \textcolor{black!65}{65.26} & $66$ & $32$ & {\fontsize{6}{7}\selectfont${\pm}12.94$} & $64$ & $21$ & {\fontsize{6}{7}\selectfont${\pm}8.88$} & 3.2 & 10/10\\
 & LogiX-GIN & \textcolor{black!65}{72.11} & {\fontseries{b}\selectfont 82} & {\fontseries{b}\selectfont 11} & {\fontsize{6}{7}\selectfont${\pm}8.30$} & $73$ & $16$ & {\fontsize{6}{7}\selectfont${\pm}10.94$} & 2.9 & 10/10\\
 & LGGNN & \textcolor{black!65}{64.21} & $80$ & $53$ & {\fontsize{6}{7}\selectfont${\pm}8.61$} & {\fontseries{b}\selectfont 75} & {\fontseries{b}\selectfont 26} & {\fontsize{6}{7}\selectfont${\pm}5.58$} & 2.9 & 10/10\\
\addlinespace[2pt]
\multirow{3}{*}{Mutagenicity} & GraphTrail & \textcolor{black!65}{57.19} & $68$ & $46$ & {\fontsize{6}{7}\selectfont${\pm}4.40$} & $67$ & $14$ & {\fontsize{6}{7}\selectfont${\pm}2.04$} & 5.3 & 10/10\\
 & LogiX-GIN & \textcolor{black!65}{55.67} & $66$ & $87$ & {\fontsize{6}{7}\selectfont${\pm}8.74$} & $61$ & $54$ & {\fontsize{6}{7}\selectfont${\pm}5.21$} & 2.9 & 7/10\\
 & LGGNN & \textcolor{black!65}{57.00} & {\fontseries{b}\selectfont 75} & {\fontseries{b}\selectfont 53} & {\fontsize{6}{7}\selectfont${\pm}1.78$} & {\fontseries{b}\selectfont 71} & {\fontseries{b}\selectfont 18} & {\fontsize{6}{7}\selectfont${\pm}1.98$} & 5.7 & 10/10\\
\addlinespace[2pt]
\multirow{3}{*}{NCI1} & GraphTrail & \textcolor{black!65}{51.80} & $66$ & $13$ & {\fontsize{6}{7}\selectfont${\pm}3.71$} & $64$ & $94$ & {\fontsize{6}{7}\selectfont${\pm}2.23$} & 6.1 & 10/10\\
 & LogiX-GIN & \textcolor{black!65}{53.09} & $65$ & $09$ & {\fontsize{6}{7}\selectfont${\pm}6.99$} & $60$ & $56$ & {\fontsize{6}{7}\selectfont${\pm}7.48$} & 2.6 & 7/10\\
 & LGGNN & \textcolor{black!65}{51.44} & {\fontseries{b}\selectfont 71} & {\fontseries{b}\selectfont 24} & {\fontsize{6}{7}\selectfont${\pm}3.69$} & {\fontseries{b}\selectfont 67} & {\fontseries{b}\selectfont 25} & {\fontsize{6}{7}\selectfont${\pm}3.46$} & 3.1 & 10/10\\
\addlinespace[2pt]
\multirow{3}{*}{PROTEINS} & GraphTrail & \textcolor{black!65}{61.25} & $61$ & $25$ & {\fontsize{6}{7}\selectfont${\pm}5.18$} & $59$ & $91$ & {\fontsize{6}{7}\selectfont${\pm}2.43$} & 1.0 & 10/10\\
 & LogiX-GIN & \textcolor{black!65}{60.71} & $65$ & $45$ & {\fontsize{6}{7}\selectfont${\pm}6.17$} & $60$ & $89$ & {\fontsize{6}{7}\selectfont${\pm}3.88$} & 1.7 & 3/10\\
 & LGGNN & \textcolor{black!65}{60.00} & {\fontseries{b}\selectfont 78} & {\fontseries{b}\selectfont 93} & {\fontsize{6}{7}\selectfont${\pm}5.57$} & {\fontseries{b}\selectfont 70} & {\fontseries{b}\selectfont 45} & {\fontsize{6}{7}\selectfont${\pm}4.38$} & 2.4 & 10/10\\
\bottomrule
\end{tabular}}
\end{minipage}
\end{table}

\paragraph{Motif Rules.}
The LGGNN motif rules use 1.0--5.7 unique motifs per dataset on average.
Mean test fidelity is 100.00\% on BA2Motifs and BAMultiShapes and ranges from 71.24\% on NCI1 to 89.17\% on BBBP for the other datasets.
On these datasets, the motif rule exceeds the constant baseline by 8.09 pp (BBBP) to 19.80 pp (NCI1).

\begin{figure}[!tb]
\centering
\includegraphics{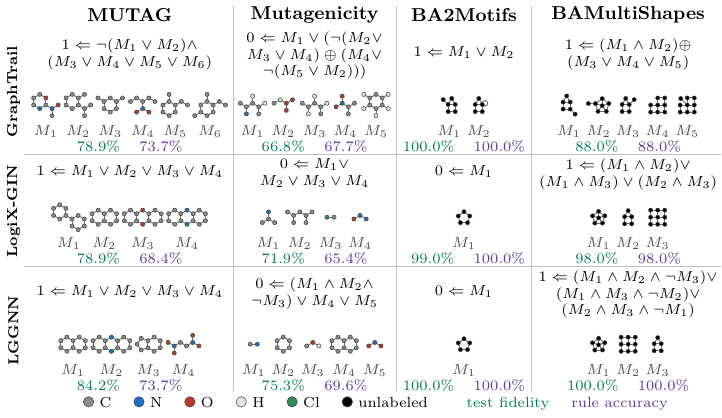}
\caption{Motif rules from GraphTrail on GIN and motif search on LogiX-GIN and LGGNN. The rule $c\Leftarrow\varphi$ predicts $c$ when $\varphi$ holds and the other class otherwise. Green denotes test fidelity and purple denotes rule accuracy.}
\label{fig:motifs}
\end{figure}

For LogiX-GIN, we search for motifs in the Hoyer-fine-tuned models, where motif candidates are nodes whose hidden units reach 0.5 for every literal of a satisfied classifier clause, plus their neighbors.
LogiX-GIN finds motif rules in 52~of~70~runs, including 3~of~10 on PROTEINS.
Figure~\ref{fig:motifs} compares GraphTrail on GIN with motif search on LGGNN and LogiX-GIN.
For each dataset and pipeline, we visualize the seed with the highest mean Jaccard overlap with the other nine motif sets.
Ties favor test fidelity closest to the median, then the lowest seed.
Among these seeds, LGGNN has the highest fidelity and rule accuracy on all four datasets, with ties on MUTAG and BA2Motifs.
LGGNN achieves the highest 10-seed mean rule accuracy across all datasets and the highest mean fidelity, except for MUTAG and BBBP (Table~\ref{tab:explanations}).
Averaged over the seven datasets, its fidelity is 85.06\%, compared to 79.43\% for LogiX-GIN and 75.26\% for GraphTrail.

On BAMultiShapes, the displayed seed-0 rule, learned by 7 of 10 LGGNN seeds, is identical to the generator's rule~\cite{glg}: predict class 1 exactly when two of the three motifs are present.
All 188 MUTAG molecules contain a nitro group, which cannot separate the classes, while the displayed rule's three fused-ring motifs occur in 100 of the 125 mutagenic and 5 of the 63 non-mutagenic molecules.

\paragraph{Convergence and Inference Time.}
Convergence time, measured with an NVIDIA RTX A5000 GPU, is the time it takes for validation accuracy to reach within 1 pp of the best value for that run.
The measurements exclude inference during training.
For LogiX-GIN, we take the best value and the convergence epoch from the epochs after warm-up, but count the time from the start, including the warm-up epochs and the full training of its GIN teacher.
The released LogiX-GIN schedule uses 3000 warm-up epochs followed by 2000 full-model epochs, while LGGNN trains directly on labels for 3000 epochs.
LogiX-GIN uses batches of 128 on Mutagenicity and BAShapes and 32 elsewhere. GIN uses 32 on BBBP, PROTEINS, Mutagenicity, and BAShapes and 128 on the other datasets.
We divide LGGNN's convergence time by that of LogiX-GIN and its teacher for each dataset and seed.
The geometric mean of these ratios is $0.07$ over the seven graph and $0.04$ over the three node datasets.
Across graph datasets, the geometric mean of LGGNN's convergence time relative to matched GIN runs is $7.2\times$.

\begin{figure}[!tbp]
\centering
\includegraphics[width=\textwidth]{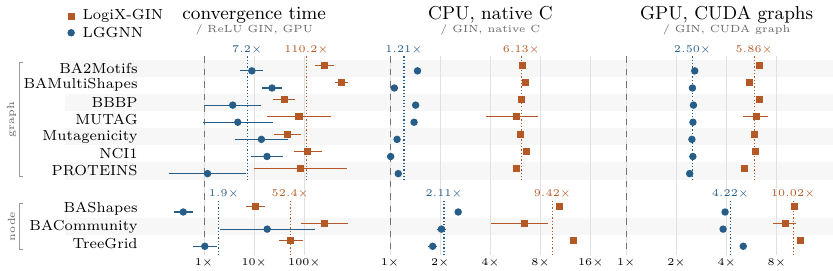}
\caption{Convergence time and inference latency relative to GIN on log axes. Convergence time ends when validation accuracy first comes within 1 percentage point of the run's best. Markers show 10-seed geometric means and geometric standard deviations for convergence, and means and standard deviations for inference. Dotted lines show geometric means over datasets.}
\label{fig:runtime}
\end{figure}

For inference, GIN, LogiX-GIN, and LGGNN are each compiled to C on the CPU and run as CUDA graphs on the GPU.
Figure~\ref{fig:runtime} reports inference latency without setup, using batches of 64 graphs or full node graphs, on an Intel Core i9-10980XE CPU (1 thread) or the GPU.
Each CPU model is compiled as one function with the same compiler flags.
Relative to GIN, the geometric-mean CPU latency is $1.21\times$ for LGGNN versus $6.13\times$ for LogiX-GIN on graph batches, and $2.11\times$ versus $9.42\times$ on node graphs.
LGGNN also stays faster than LogiX-GIN on the GPU, where the corresponding ratios are $2.50\times$ versus $5.86\times$ for graph batches and $4.22\times$ versus $10.02\times$ for node graphs.

\section{Conclusion}
\label{sec:conclusion}

We introduced LGGNN, which uses logic gates and can be trained directly from labeled data without a teacher GNN.
Under the conditions in Section~\ref{sec:rules}, all hidden and predicted values can be reproduced using the circuit rules.
The node-threshold bits can be expressed in graded modal logic for binary node features.
The motif rules have the highest mean rule accuracy among the tested methods.
LGGNN achieves an average test accuracy of 87.16\% across seven graph datasets, compared to 86.74\% for GIN.
Thus, LGGNN combines competitive accuracy with exact, though large, circuit rules and compact, but approximate, motif rules.

However, exact reproduction of the model does not guarantee that the clauses are causally relevant, minimally sufficient, or faithful under perturbations~\cite{azzolin25}.
Furthermore, with fixed thresholds, multiple sums of neighbor values can map to the same bit value, so this encoding is not injective.
GIN's expressiveness construction, by contrast, relies on injective mappings~\cite{gin}.
Although injectivity is lost, other features and node counts from sum pooling can still distinguish the final readouts.

Some detail is lost in the motif rules.
The presence of subgraphs is recorded, but their frequency and numerical attributes are omitted.
As a result, count conditions present in the circuit rules are missing from the motif rules.
In addition, the absence conditions lack witness nodes, and pendant atoms, such as the oxygens in a nitro group, can be removed by 2-core reduction.
Finally, both representations were evaluated only on graph classification datasets and neither was evaluated in any user study.

\begin{credits}
\subsubsection{\ackname} This research was in part funded by the Research Center Trustworthy Data Science and Security (\url{https://rc-trust.ai}), one of the Research Alliance centers within the University Alliance Ruhr (\url{https://uaruhr.de}).
\end{credits}

\bibliographystyle{splncs04}
\bibliography{references}
\end{document}